\documentclass[11pt,letterpaper]{article}
\usepackage[T1]{fontenc}
\usepackage[utf8]{inputenc}
\usepackage{mathptmx}
\usepackage[margin=1in]{geometry}
\usepackage{amsmath,amssymb}
\usepackage{graphicx}
\usepackage{booktabs}
\usepackage{longtable}
\usepackage[hyphens]{url}
\usepackage[numbers,sort&compress]{natbib}
\usepackage{caption}
\usepackage{setspace}
\usepackage{xcolor}
\usepackage[colorlinks=true,allcolors=black,breaklinks=true]{hyperref}

\title{Conditional Gains from Large Language Model Responses in Estimating Depressive Symptoms among Older Adults}
\author{Namwoo Kim\textsuperscript{1}, Yoonjin Yoon\textsuperscript{1,2,*}\\[0.5em]
\small\textsuperscript{1}Urban AI Institute, Korea Advanced Institute of Science and Technology\\
\small\textsuperscript{2}Civil and Environmental Engineering, Korea Advanced Institute of Science and Technology\\
\small\textsuperscript{*}Corresponding author: Yoonjin Yoon}
\date{}

\begin{document}

\maketitle
\onehalfspacing

\begin{abstract}
As populations age, understanding how depressive symptoms vary across demographic subgroups is increasingly important for public health planning, yet collecting sufficient survey data remains costly and time-consuming. We examined whether and under what conditions large language model (LLM)-generated responses are useful as predictors in survey-based estimation. Using a large health survey of older adults in Korea, we generated PHQ-9 responses from individual demographic and health profiles and evaluated models fitted to repeatedly drawn survey samples against distributions observed in the full dataset. Despite substantial biases in generated responses, their use as predictors reduced estimation errors, although the magnitude of these reductions varied across estimation methods and diminished with increasing sample size. When fitted to the observed responses of 200 sampled respondents, a model using LLM-derived predictors yielded 26.6\% lower mean absolute error in prevalence estimation than an established survey estimation method fitted to the same respondents. Providing individual-level health information to LLMs reduced prevalence estimation errors by 25.9\% compared with using demographic information alone. When only demographic attributes were available, modeling them directly sometimes yielded more accurate estimates. Similar patterns emerged in two additional surveys involving a different screening instrument and a different country.
\end{abstract}

\section{Introduction}

As populations age worldwide \citep{WHO2020Decade, department2024world}, understanding how depressive symptoms vary across demographic subgroups is increasingly important for public health planning. Late-life depression is associated with functional decline, cognitive impairment, and increased mortality \citep{alexopoulos2005, blazer2003}. Questionnaires such as the Patient Health Questionnaire-9 (PHQ-9) \citep{kroenke2001} and the Short Geriatric Depression Scale (SGDS) \citep{yesavage19869} are widely used to assess depressive symptoms. However, reliably estimating the distribution of depressive symptom severity within demographic subgroups requires sufficient survey data, which can be costly and time-consuming to collect.

Large language models (LLMs) offer a potential means of complementing human survey data. Given an individual's profile, an LLM can complete a questionnaire as a hypothetical respondent. Such \emph{virtual respondents} have attracted growing interest \citep{argyle2023, dillion2023, cao2025, yu2025, ashokkumar2026, karetnikov2026proxies, villarreal2026}. However, their responses can differ substantially from those of human respondents \citep{santurkar2023, bisbee2024, qu2024performance, chen2026economic}. They may yield systematically biased estimates, overstating depressive symptoms \citep{keough2026} or happiness \citep{fang2026happiness}. The ability to generate questionnaire responses across demographic subgroups therefore does not ensure accurate estimates of their health outcomes.

Previous studies have examined whether LLM-generated survey responses reproduce human responses or whether estimates derived from them can be corrected using small human samples \citep{angelopoulos2023, egami2023, krsteski2026}. Less is known about whether using LLM-generated responses as predictors can improve subgroup-level health estimation beyond what can be achieved with existing statistical methods and limited survey data. Rather than treating LLM-generated responses as estimates to be used directly or corrected, we consider an approach in which they serve as predictors in a statistical model. Questionnaire responses are generated for each individual in a population frame containing demographic and, where available, health attributes. A statistical model fitted to observed survey data then relates these generated responses to observed outcomes, and the resulting predictions are aggregated within subgroups across the frame. Whether this approach improves estimation accuracy depends not only on the information captured by LLM-generated responses but also on the amount of observed survey data, the choice of estimation method, and the information available in the population frame.

Here, we investigate these questions using survey data on depressive symptoms among older adults in Korea. We treat respondents from a large health survey as a fixed finite population and repeatedly draw smaller samples, evaluating subgroup estimates against the corresponding distributions observed in the full dataset. Across sample sizes ranging from 200 to 2,000 respondents, we compare models using LLM-derived predictors with those using the raw attributes, as well as with direct estimation and multilevel regression and poststratification (MRP). We further examine how estimation performance varies with the availability of individual-level health information, whether publicly available aggregate health statistics can partially compensate for its absence, and how the resulting estimates compare with subgroup distributions carried forward from a previous survey wave.

We find that LLM-generated responses can improve subgroup-level estimation when used as predictors, despite substantial biases in the responses themselves. The improvements were most pronounced when survey samples were small and individual-level health information was available, but diminished as the sample size increased. When only demographic attributes were available, conventional models using these attributes directly sometimes yielded more accurate estimates. Similar patterns were observed in additional surveys involving a different screening instrument and a different country. These findings suggest that LLM-generated responses can complement conventional survey-based estimation under specific conditions, rather than provide a general solution to limited survey data.
\section{Results}
\label{sec:results}
\subsection{Raw LLM responses preserve subgroup rankings despite biased estimates}

We treated approximately 80,000 respondents aged 65 years or older in the 2025 Korea Community Health Survey (KCHS) as a finite population, hereafter referred to as the frame. Using English-language prompts, we asked three open-weight LLMs to complete the PHQ-9 \citep{spitzer1999, kroenke2001} for each individual in the frame based on their demographic and health attributes. We then drew small survey samples from the frame, retaining observed PHQ-9 responses only for sampled individuals. We evaluated how accurately each estimator estimated the distribution of depressive symptom severity and the prevalence of clinically significant depressive symptoms across 73 subgroups defined by age, sex, education, and household type.

\begin{figure}[htbp]
\centering
\includegraphics[width=\textwidth]{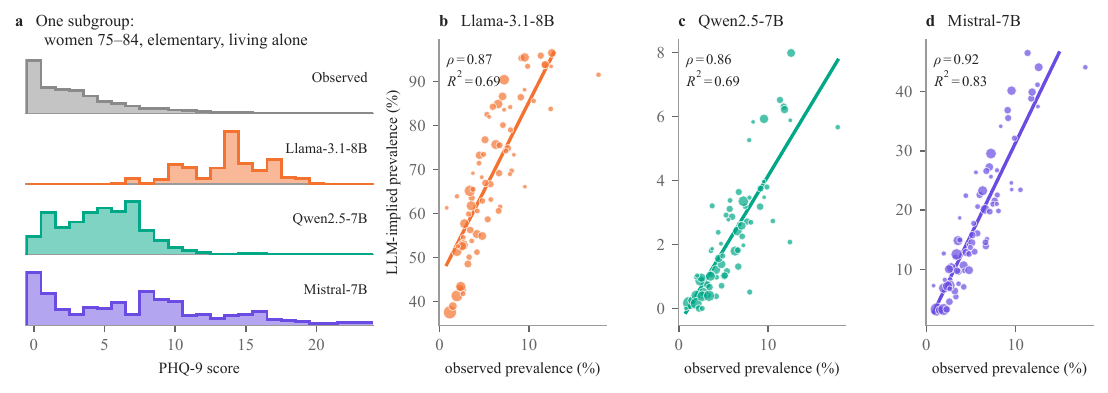}
\caption{\textbf{Raw LLM responses are miscalibrated but preserve the ordering of subgroups.} \textbf{a}, PHQ-9 score distribution in one subgroup, observed and generated by each LLM. \textbf{b--d}, Prevalence of clinically significant symptoms (PHQ-9 $\geq 10$) implied by each LLM, defined as the share of frame members whose sum of the nine expected item responses was 10 or higher, against the observed prevalence.}
\label{fig:motiv}
\end{figure}

We first examined whether raw LLM responses could be used directly to estimate depressive symptoms (Fig.~\ref{fig:motiv}). The distributions of LLM-generated PHQ-9 scores differed markedly from the observed distribution and across the three LLMs. The estimated prevalence of clinically significant depressive symptoms ranged from 1.7\% to 63.6\% across the three LLMs, compared with an observed prevalence of 4.8\% (Supplementary Table~\ref{tab:raw}). Despite these discrepancies in absolute levels, the prevalence implied by each LLM was strongly rank-correlated with the observed prevalence across subgroups (Spearman's $\rho$ = 0.86--0.92 across the three LLMs; Supplementary Table~\ref{tab:raw}). These findings suggest that although raw LLM responses are unreliable as direct estimates, they retain information about the relative ordering of subgroups. We therefore examine whether, and under what conditions, using these responses as predictors improves subgroup-level estimates.

\subsection{LLM responses improve subgroup estimation, particularly in small surveys}
\label{sec:res-main}

We next examined whether LLM-generated responses could serve as informative predictors for estimating subgroup-level distributions of depressive symptom severity from small survey samples. For each individual in the population frame, we constructed a nine-dimensional vector $\phi$ comprising the expected responses to the nine PHQ-9 items, calculated from the LLM's token probabilities. For each survey sample of $n$ respondents drawn from the frame, we fitted statistical models to their observed PHQ-9 responses to estimate the probability of meeting or exceeding each PHQ-9 severity threshold from $\phi$. We then applied the fitted models to the LLM-derived predictors of all individuals in the population frame and averaged the predicted probabilities within each subgroup. The resulting cumulative probabilities were used to derive the distribution of depressive symptom severity and the prevalence of clinically significant depressive symptoms (PHQ-9 $\geq 10$). For comparison, we repeated the same estimation procedure using the raw demographic and health attributes, denoted $x$, in place of $\phi$. We also considered direct estimation, in which subgroup estimates were calculated from the observed responses of sampled individuals within each subgroup. For subgroups with no sampled respondents, we used the estimate obtained from the entire survey sample. We evaluated estimation accuracy for $n=200$, 400, 600, 800 and 2,000, with 200 survey samples for each $n$. Details of the estimation procedures are provided in Methods.

Direct estimation yielded higher estimation errors than all model-based approaches at every sample size examined (Table~\ref{tab:size}). The total variation distance (TVD) for subgroup-level severity distributions was 0.208 at $n=200$ and 0.132 at $n=2{,}000$. Among the model-based approaches, differences in estimation accuracy between models using $x$ and those using $\phi$ were particularly pronounced at smaller sample sizes. With gradient-boosted trees and both demographic and individual-level health attributes available in the population frame, replacing $x$ with $\phi$ reduced TVD from 0.063 to 0.052 at $n=200$, whereas the difference narrowed to 0.004 at $n=800$ and the two yielded similar TVD at $n=2{,}000$ (0.037 and 0.036). A similar pattern was observed in the estimation of the prevalence of clinically significant depressive symptoms (PHQ-9 $\geq 10$). The mean absolute error (MAE) decreased from 2.48 to 2.07 at $n=200$, compared with a decrease from 1.35 to 1.29 at $n=2{,}000$.

The reduction in estimation error associated with $\phi$ persisted under stratified sampling, which ensured that each subgroup was represented by at least one respondent (Supplementary Table~\ref{tab:npj-main}). In paired comparisons based on identical survey samples of $n=200$ with demographic and health attributes, estimates based on $\phi$ had lower prevalence errors than those based on $x$ in 66--77\% of the 200 survey samples with gradient-boosted trees, depending on the LLM, and in 66--96\% across the three models (Supplementary Table~\ref{tab:npj-paired}).

We also compared these models with multilevel regression and poststratification (MRP) \citep{park2004mrp, ghitza2013deep}, which uses partial pooling across subgroups and was fitted using the raw attributes $x$ without incorporating LLM-generated responses. At $n=200$, MRP yielded higher estimation errors than all three models using $\phi$. As the sample size increased, this difference narrowed, with MRP approaching the estimation accuracy of the models using $\phi$ at $n=2{,}000$. A similar pattern was observed in prevalence estimation. These results suggest that models using LLM-derived predictors offer an advantage over MRP when fitted to very small survey samples (e.g., $n=200$), but that this advantage becomes increasingly limited as the survey sample size increases.

\begin{table}[htbp]\centering\small
\caption{\textbf{Error of subgroup estimates by survey size, estimator and input.} Results are averaged over 200 survey samples under simple random sampling.}
\label{tab:size}
\setlength{\tabcolsep}{5pt}
\begin{tabular}{rcccccccc}
\toprule
 & & & \multicolumn{2}{c}{Logistic regression} & \multicolumn{2}{c}{Random forest} & \multicolumn{2}{c}{Gradient-boosted trees} \\
\cmidrule(lr){4-5}\cmidrule(lr){6-7}\cmidrule(lr){8-9}
$n$ & Direct & MRP ($x$) & $x$ & $\phi$ & $x$ & $\phi$ & $x$ & $\phi$ \\
\midrule
\multicolumn{9}{l}{\emph{Severity distribution error (TVD)}} \\
200 & 0.208 & 0.084 & 0.073 & 0.049 & 0.065 & 0.050 & 0.063 & 0.052 \\
400 & 0.210 & 0.069 & 0.058 & 0.041 & 0.050 & 0.042 & 0.052 & 0.044 \\
600 & 0.196 & 0.060 & 0.051 & 0.039 & 0.045 & 0.040 & 0.047 & 0.042 \\
800 & 0.186 & 0.056 & 0.047 & 0.038 & 0.042 & 0.038 & 0.044 & 0.040 \\
2{,}000 & 0.132 & 0.042 & 0.037 & 0.035 & 0.035 & 0.035 & 0.037 & 0.036 \\
\midrule
\multicolumn{9}{l}{\emph{Prevalence error, PHQ-9 $\geq 10$ (MAE, percentage points)}} \\
200 & 7.44 & 2.83 & 2.69 & 1.98 & 2.49 & 1.96 & 2.48 & 2.07 \\
400 & 7.64 & 2.35 & 2.10 & 1.58 & 1.92 & 1.56 & 1.95 & 1.63 \\
600 & 7.39 & 2.15 & 1.89 & 1.50 & 1.71 & 1.46 & 1.78 & 1.53 \\
800 & 7.26 & 2.03 & 1.72 & 1.43 & 1.52 & 1.37 & 1.62 & 1.43 \\
2{,}000 & 5.35 & 1.57 & 1.39 & 1.31 & 1.26 & 1.22 & 1.35 & 1.29 \\
\bottomrule
\end{tabular}
\end{table}

\subsection{Estimation error across subgroups with different prevalence}
\label{sec:res-highrisk}

\begin{figure}[htbp]
\centering
\includegraphics[width=\textwidth]{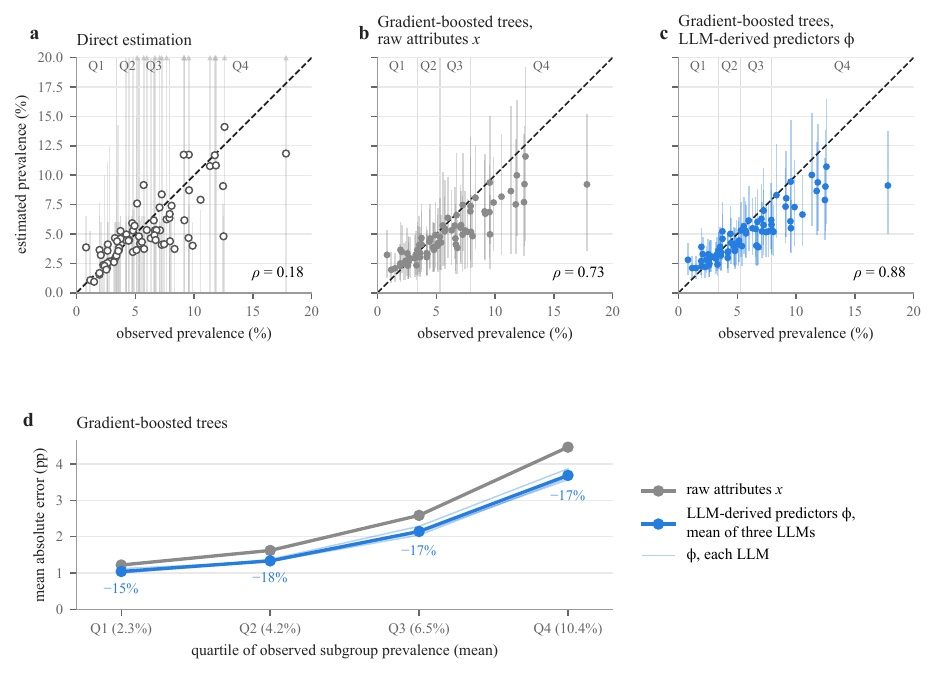}
\caption{\textbf{Estimated against observed prevalence across subgroups.} \textbf{a--c}, Each point represents a subgroup, with observed prevalence on the horizontal axis and mean estimated prevalence across survey samples on the vertical axis. Vertical bars indicate the 10th and 90th percentiles of the estimates. The light gray vertical lines mark the quartiles of observed prevalence. Spearman's rank correlation ($\rho$) was calculated across subgroups for each survey sample and averaged across surveys. \textbf{d}, Mean absolute error of gradient-boosted trees by quartile of the observed prevalence.}
\label{fig:highrisk}
\end{figure}

Since the errors above were averaged over subgroups, a reduction in average error does not guarantee a reduction in the subgroups with the highest prevalence. We therefore compared the estimated and observed prevalence in each of the 73 subgroups at $n=200$ (Fig.~\ref{fig:highrisk}a--c) and summarized the errors by quartile of the observed prevalence (Fig.~\ref{fig:highrisk}d). Direct estimates varied widely across survey samples, and the ordering of subgroups they implied was only weakly related to the observed ordering (Spearman's $\rho=0.18$). Gradient-boosted trees produced more stable estimates, and replacing $x$ with $\phi$ brought them closer to the observed values ($\rho$, from 0.73 to 0.85--0.90). The absolute error increased with the observed prevalence for all three approaches, but replacing $x$ with $\phi$ reduced it every quartile. However, all three approaches underestimated prevalence in the highest quartile.

\subsection{Comparison with the previous survey wave}
\label{sec:res-prev}

\begin{figure}[htbp]
\centering
\includegraphics[width=\textwidth]{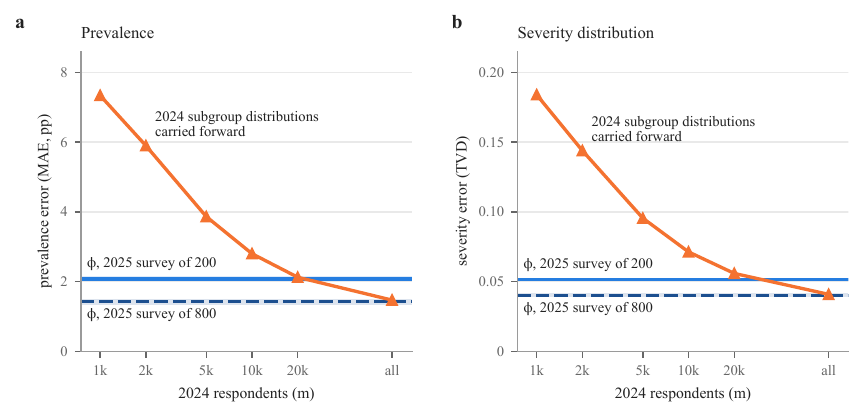}
\caption{\textbf{Comparison with the previous survey wave.} Subgroup distributions of the 2024 wave carried forward from $m$ respondents (orange), compared with gradient-boosted trees using $\phi$ (mean of the three LLMs) with a 2025 survey of 200 or 800 respondents. \textbf{a}, Prevalence error (MAE). \textbf{b}, Severity-distribution error (TVD).}
\label{fig:budget}
\end{figure}

Survey agencies often have access to data from previous waves of the same survey, which provide another source of information that requires no responses from the current survey. We therefore compared gradient-boosted trees using $\phi$ with an approach that carried forward the subgroup severity distributions observed in the 2024 wave (Fig.~\ref{fig:budget}). Carrying forward the 2024 distributions yielded higher TVD and MAE than gradient-boosted trees using $\phi$ with 200 respondents from the 2025 survey unless more than 20,000 previous-wave respondents were used. With all 83,614 previous-wave respondents, its errors were similar to those obtained using $\phi$ with 800 respondents. These results suggest that data from previous survey waves can be informative when available in large numbers, whereas LLM-derived predictors combined with a small current survey achieved broadly comparable accuracy with far fewer respondents.

\subsection{Estimation performance under different levels of frame information}
\label{sec:res-size}

The preceding analyses assumed that both demographic and individual-level health attributes were available in the population frame. However, individual-level health information may not be available in practice. We therefore examined how estimation performance changed when only demographic attributes were available in the frame.

When LLM responses were generated using demographic attributes alone, their advantage over using the same attributes directly as predictors was more limited. With gradient-boosted trees at $n=200$, using LLM-derived predictors yielded a lower TVD than using the raw attributes $x$, a reduction of 6\% compared with 18\% when health attributes were available. At $n=2{,}000$, the two yielded similar TVD, and for two of the three LLMs the raw attributes $x$ yielded slightly lower TVD (Supplementary Table~\ref{tab:supp-frame-llm}).

\begin{figure}[htbp]
\centering
\includegraphics[width=\textwidth]{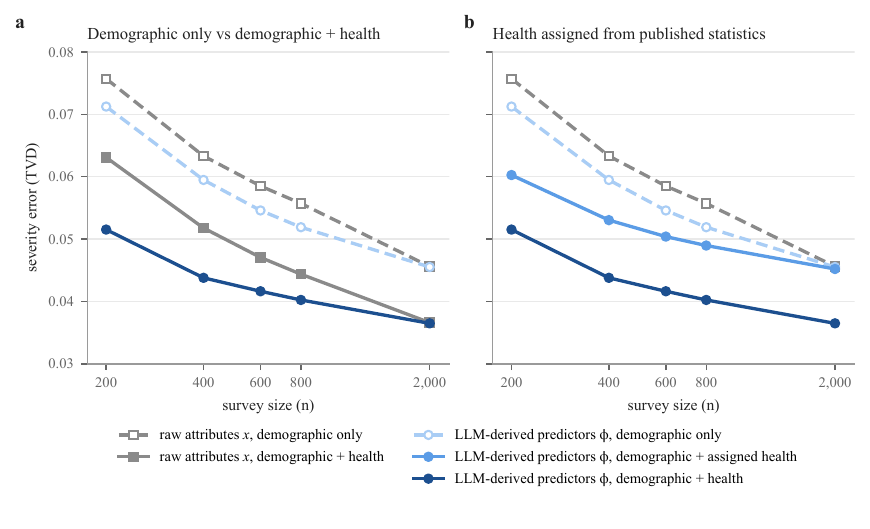}
\caption{\textbf{Estimation error under different levels of frame information.} Severity-distribution error (TVD) of gradient-boosted trees against survey size; $\phi$, mean of the three LLMs. \textbf{a}, Raw attributes $x$ (gray) and LLM-derived predictors $\phi$ (blue) with demographic attributes only (dashed) or with demographic and health attributes (solid). \textbf{b}, LLM-derived predictors $\phi$ with demographic attributes only, with health assigned from published statistics, and with the observed health attributes; dashed gray, raw attributes $x$ with demographic attributes only. Results for each LLM are given in Supplementary Table~\ref{tab:supp-frame-llm}, and for all three learners at $n=200$ in Supplementary Table~\ref{tab:supp-proxy-learners}.}
\label{fig:proxy}
\end{figure}

The availability of individual-level health information had a greater impact on estimation performance when using LLM-derived predictors than when using the raw attributes $x$. With gradient-boosted trees at $n=200$, providing health attributes to the LLM in addition to demographic attributes reduced TVD from 0.071 to 0.052, whereas using these additional attributes directly as predictors reduced TVD from 0.076 to 0.063 (Fig.~\ref{fig:proxy}a). These findings suggest that the informativeness of LLM-derived predictors depends on the individual-level information provided to the LLM. When this information is limited to demographic attributes, conventional statistical models using these attributes directly may provide comparable or more accurate estimates as the survey sample size increases.

We next examined whether health information derived from published statistics could partially compensate for the absence of individual-level health attributes in the frame. We assigned values for functional limitation, self-rated health and alcohol consumption in the past year to each individual in the demographic-only frame using the marginal distributions reported in the 2023 National Survey of Older Koreans \citep{kang2023nsok} (Supplementary Section~\ref{sec:supp-proxy}). The models were fitted using health information reported by the sampled respondents. With gradient-boosted trees at $n=200$, incorporating the assigned health attributes into the LLM prompts recovered 58\%, 72\% and 33\% of the TVD reduction obtained using observed individual-level health attributes for Llama-3.1-8B, Qwen2.5-7B and Mistral-7B, respectively (Supplementary Tables~\ref{tab:supp-frame-llm} and~\ref{tab:supp-proxy-learners}). With the assigned health attributes, estimates based on $\phi$ with 200 respondents achieved TVD values of 0.058--0.064, compared with 0.076 using the raw demographic attributes $x$ with the same number of respondents. The reduction in estimation error associated with the assigned health attributes diminished as the survey sample size increased, and at $n=2{,}000$ estimates based on $\phi$ with the assigned health attributes were comparable to those based on the raw demographic attributes $x$.

\subsection{Similar patterns with another instrument and in another country}
\label{sec:transfer}

\begin{figure}[htbp]
\centering
\includegraphics[width=\textwidth]{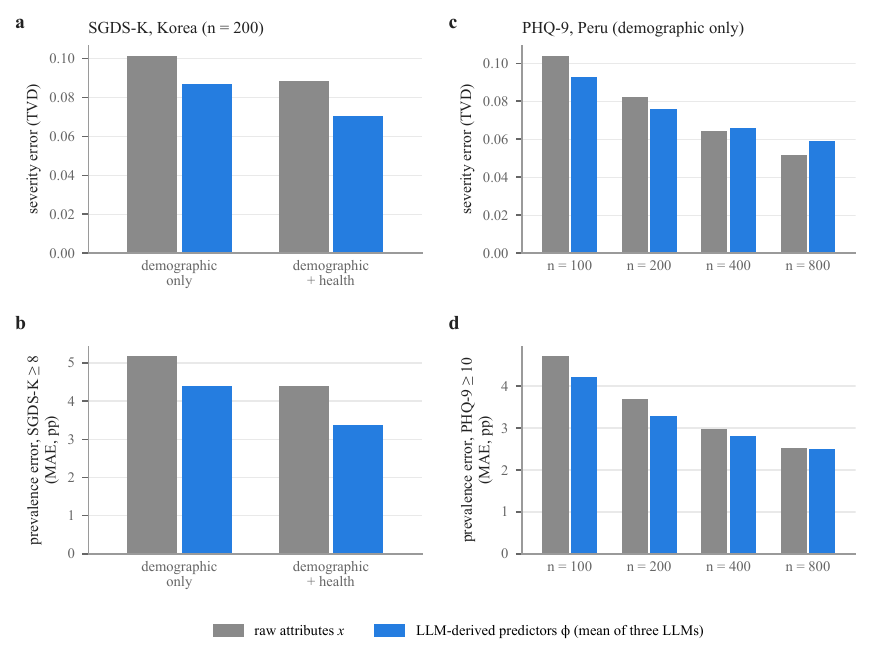}
\caption{\textbf{Similar patterns with another instrument and in another country.} Gradient-boosted trees on the raw attributes $x$ (gray) or the LLM-derived predictors $\phi$ (blue; mean of three LLMs). \textbf{a,b}, SGDS-K, National Survey of Older Koreans 2023 ($n=200$), with and without health attributes. \textbf{c,d}, PHQ-9, ENDES 2023, Peru (demographic attributes only), $n=100$, 200, 400 and 800. }
\label{fig:general}
\end{figure}

To examine whether the findings from the main analysis were specific to the KCHS and the PHQ-9, we repeated the analysis using two additional survey datasets (Supplementary Section~\ref{sec:supp-transfer}). We first used the 2023 National Survey of Older Koreans \citep{kang2023nsok}, which measures depressive symptoms using the 15-item SGDS-K \citep{cho1999validation, bae2004development} (9,951 respondents; the 48 subgroups with at least 30 respondents were evaluated). Depressive symptom severity was summarized in four score bands defined by cut-points of 5, 8 and 11. With gradient-boosted trees and individual-level health attributes available in the frame, replacing the raw attributes $x$ with the LLM-derived predictors $\phi$ at $n=200$ reduced TVD from 0.088 to 0.069--0.071 and the MAE in prevalence estimation (SGDS-K $\geq 8$) from 4.40 to 3.27--3.43 (Fig.~\ref{fig:general}a,b). The reductions in estimation error were generally smaller when only demographic attributes were available.

We next used the 2023 Demographic and Family Health Survey of Peru (ENDES) \citep{inei2023endes}, comprising 3,262 respondents aged 65 years or older across 12 subgroups. Depressive symptoms were measured using the PHQ-9, and only demographic attributes were used as inputs. With gradient-boosted trees, replacing $x$ with $\phi$ reduced TVD for all three LLMs at $n=100$ (from 0.104 to 0.089--0.096) and $n=200$ (from 0.082 to 0.073--0.077). At $n=400$, TVD was similar with $x$ and $\phi$, and at $n=800$ it was lower with $x$.

These findings were consistent with those of the main analysis. LLM-derived predictors reduced subgroup estimation errors in small surveys, with generally larger reductions when individual-level health attributes were available. Furthermore, the reductions in estimation error diminished as the survey sample size increased.

\section{Discussion}

In this study, we examined the conditions under which LLM-generated questionnaire responses are informative for subgroup-level estimation of depressive symptoms among older adults. Although the generated responses did not accurately reproduce observed symptom distributions, their use as predictors in statistical models fitted to small human surveys improved estimation accuracy under certain conditions. The improvements varied with survey sample size, the choice of estimation method, and the information available in the population frame. Similar patterns were observed in additional surveys involving a different screening instrument and a different country.

Previous studies have documented systematic discrepancies between LLM-generated and human responses, including biases in response distributions and within-group heterogeneity \citep{santurkar2023, durmus2024, bisbee2024, wang2025misportray, chen2026economic, cummins2026montecarlo}. Our findings are consistent with these observations but suggest that the ability of LLMs to reproduce human responses may not be sufficient to assess their usefulness for survey-based estimation. When generated responses are used as predictors rather than direct estimates, their contribution also depends on how they are incorporated into the estimation procedure. In our evaluation, the improvements obtained using LLM-derived predictors diminished as survey sample size increased and varied across estimation methods. Assessments of their usefulness should therefore consider the accuracy achievable through conventional estimation methods using the same available information.

The availability of individual-level health information was particularly important in our evaluation. When LLM responses were generated from demographic attributes alone, improvements in estimation accuracy were smaller, and directly using these attributes sometimes yielded more accurate estimates. This has implications for the applicability of LLM-derived predictors in public health surveys. Although demographic attributes may be available from population registers or administrative records, relevant individual-level health attributes may be unavailable. Our results suggest that publicly available aggregate health statistics may partially compensate for the absence of such information, although they cannot fully recover the relationships among individual-level attributes. The feasibility of using LLM-derived predictors should therefore be considered in relation to the information available in the population frame, rather than survey sample size alone.

In practical public health settings, LLM-derived predictors may be relevant to small community health assessments or interim assessments between larger survey waves, where subgroup-level estimates are needed but extensive data collection is difficult. However, a small contemporary survey is not necessarily the only source of information available for estimation. Our comparison with previous survey data illustrates that estimates carried forward from a recent large survey can be competitive with those obtained using LLM-derived predictors and a small contemporary survey. Decisions about whether to incorporate LLM-generated responses should therefore account for the availability of existing survey data and the accuracy achievable using these data through conventional estimation methods.

This study has several limitations that point to directions for future research. First, although we examined different screening instruments and populations, our evaluation was limited to depressive symptoms assessed using self-report questionnaires. As populations age, survey-based assessments of a broader range of health conditions and functional limitations will become increasingly important for public health planning. Future research should examine whether the patterns observed in this study extend to other health outcomes among older adults, including those assessed through clinical evaluations or objective health measurements.

Second, our evaluation was restricted to cross-sectional estimates using three open-weight LLMs with 7--8 billion parameters. Further studies are needed to determine whether our findings hold across LLMs of different sizes and architectures, and whether LLM-derived predictors are similarly informative for estimating changes in subgroup-level health outcomes over time.

Third, our evaluation was based on repeated sampling from existing survey data, whereas actual survey participation among older adults may vary with their demographic and health characteristics. Further research is needed to establish how the informativeness of LLM-derived predictors can be assessed in practical survey settings and whether the observed improvements persist in the presence of selective participation and non-response.

Finally, our evaluation focused on point estimation accuracy at different survey sample sizes without considering the practical costs of conducting public health surveys. Although using LLM-derived predictors may reduce the number of survey respondents needed to achieve a given level of accuracy, this does not necessarily translate into reductions in the overall time and resources required to conduct a survey. Future research should evaluate these approaches in actual survey settings, accounting for the costs and time associated with participant recruitment, data collection, and the generation of LLM-derived predictors. Such evaluations would help determine whether the observed gains in estimation accuracy translate into practical advantages in conducting public health surveys.

\section{Methods}
\label{sec:methods}

\subsection{Problem setup}
\label{sec:setup}

\subsubsection{Analytic sample, frame and survey sample size}
We examined the estimation of depressive symptoms among older adults across demographic subgroups using small survey samples. South Korea, one of the most rapidly aging countries, where adults aged 65 years or older reached 20\% of the population in 2024, provides a relevant setting \citep{OECD2024Korea, han2023monitoring}. Our analytic sample comprised 83,787 respondents aged 65 years or older from the 2025 KCHS, covering 15 provinces, with complete PHQ-9 responses and LLM-generated responses (Supplementary Section~\ref{sec:supp-chs}). Each respondent was characterized by seven demographic attributes: province of residence, age, sex, education, marital status, household type, and monthly household income. Depressive symptoms were measured with the PHQ-9, whose nine symptom items are rated $0$--$3$ by frequency over the preceding two weeks and summed into a total score $Y\in\{0,\dots,27\}$, higher values indicating more severe symptoms \citep{kroenke2001}.

We treated the analytic sample as a finite population (the frame), using its observed PHQ-9 responses as reference values for evaluation. Subgroup estimates computed from these responses are referred to as true values. Because survey weights were not applied, these values describe the analytic sample rather than the national population aged 65 years or older. We drew survey samples of size $n$ from the frame without replacement, observing only the PHQ-9 responses of the sampled individuals. For each $n$, we generated 200 draws using a fixed random seed and evaluated all estimators on the same draws. Results from stratified sampling, which assigned one respondent to each subgroup and allocated the remaining respondents in proportion to subgroup size, are reported in Supplementary Table~\ref{tab:npj-main}. All estimators used the sampled respondents without survey weights.

We considered two conditioning regimes. In the \emph{demographic-only} regime, both the LLM and the raw-attribute comparator used the seven demographic attributes. In the \emph{demographic-and-health} regime, they additionally used self-reported chronic conditions (hypertension, diabetes, osteoporosis), mobility, pain, whether they had been confined to bed at any point during the past month, current smoking, and walking days per week. The LLM received age in years and household income as an amount, whereas the comparator used dummy-coded age groups (65--74, 75--84, or 85 and older), sex, education, marital status, household type, and province; income entered as a linear term with a missing-value indicator, and health items were added in the second regime.

\subsubsection{Estimands}
Our objective is to estimate the prevalence of clinically significant depressive symptoms and the distribution of symptom severity for demographic subgroups. We defined a subgroup by four demographic attributes, age group (three levels) $\times$ sex $\times$ education (four levels) $\times$ household type (four levels). Of the 96 possible subgroups, we evaluated the 73 with at least 100 frame members, which contain 98.7\% of the frame (results for the 88 subgroups with at least 30 frame members are given in Supplementary Table~\ref{tab:size-cell30}).

We estimated two complementary quantities. The primary estimand is the full severity distribution of each subgroup, namely the proportions of its members in the five standard PHQ-9 severity bands: none--minimal ($0$--$4$), mild ($5$--$9$), moderate ($10$--$14$), moderately severe ($15$--$19$) and severe ($20$--$27$) \citep{kroenke2001}. The secondary estimand is the prevalence of clinically significant depressive symptoms within each subgroup,
\[
\pi_g(\tau)=\Pr(Y\ge\tau\mid g),
\]
evaluated at the standard screening threshold $\tau=10$. Both estimands are functions of the exceedance probabilities at the band cut-points $c_1,\dots,c_4=5,10,15,20$: the band proportions are obtained by differencing,
\begin{equation}
p_{gk}=\pi_g(c_{k-1})-\pi_g(c_k),\qquad k=1,\dots,5,\quad c_0=-\infty,\ c_5=+\infty,
\label{eq:bands}
\end{equation}
so our method estimated these exceedance probabilities directly.

\subsection{LLM-derived predictors as model input}
\label{sec:method}

\subsubsection{Construction of the LLM-derived predictors}

For every individual $i$ in the frame, we rendered a persona from the attributes of the conditioning regime and prompted an instruction-tuned LLM to answer each PHQ-9 item, one item per query, in the official questionnaire wording with its four response options. We used three open-weight models, Llama-3.1-8B-Instruct \citep{llama3_2024}, Qwen2.5-7B-Instruct \citep{qwen25_2024} and Mistral-7B-Instruct-v0.3 \citep{jiang2023mistral}, prompted in English (the SGDS-K analysis used Korean prompts). The system prompt asked the model to answer as the person described and to output a single option number, without instructions on how older adults should be portrayed (Supplementary Section~\ref{sec:supp-prompts}). Depression symptoms were never provided to the model.

Rather than sampling a discrete response for each item, we computed its expected response from the model's token probabilities,
\begin{equation}
\hat r_{ij}
=
\sum_{v=0}^{3}
v\,P(r_{ij}=v\mid x_i),
\label{eq:expected_score}
\end{equation}
where the probabilities are those of the four option tokens at the answer position, read from the top-20 log-probabilities and renormalized over the four options. These quantities are not PHQ-9 measurements and are not intended to reproduce observed PHQ-9 responses directly. Their scale has no clinical interpretation, and in our data they retained the ordering of subgroups but not the absolute level of depressive symptoms (Fig.~\ref{fig:motiv}), motivating the survey-based calibration described in the next section.

We collected the nine expected item responses into a vector,
\[
\phi_i
=
\left(\hat r_{i1},\dots,\hat r_{i9}\right)^\top,
\]
and used it as the LLM-derived predictors throughout.

\subsubsection{Calibration on a small survey}

Because the LLM-derived predictors misestimate the absolute level of depressive symptoms, they are unsuitable for direct prevalence estimation.

Instead, we used them as an alternative representation of the raw attributes $x$ and examined whether statistical models fitted to observed survey responses can exploit them for subgroup-level estimation. The labeled survey was used to learn a statistical mapping from the LLM-derived predictors to the observed PHQ-9 outcomes, which was then applied to every individual in the population frame to obtain calibrated exceedance probabilities.

Using the labeled survey, we estimated the conditional probability of exceeding each relevant PHQ-9 threshold $\tau\in{5,10,15,20}$:

\begin{equation}
\Pr(Y_i\geq\tau\mid\phi_i)=f_\tau(\phi_i).
\label{eq:link}
\end{equation}

To evaluate the effect of the input representation, we fitted three statistical learners separately to the raw attributes $x_i$ and the LLM-derived predictors $\phi_i$: proportional-odds logistic regression, random forests, and gradient-boosted trees.

For proportional-odds logistic regression \citep{mccullagh1980}, the conditional probabilities were modeled as

\begin{equation}
f_\tau(\phi_i)=\sigma\!\left(\beta^\top\phi_i-\kappa_\tau\right),\qquad \kappa_5<\kappa_{10}<\kappa_{15}<\kappa_{20},
\label{eq:link-lr}
\end{equation}

where $\sigma(\cdot)$ is the logistic function, $\beta$ is a common slope vector shared across thresholds, and $\kappa_\tau$ are ordered cutpoints. The model was fitted on standardized inputs by maximizing the log-likelihood with a ridge penalty of $\tfrac{\lambda}{2}\lVert\beta\rVert^2$. The regularization parameter $\lambda$ was selected separately for each representation from ${0.1,0.2,0.5,1,2,5,10}$ using three-fold cross-validated log-likelihood within the sampled respondents.

Random forests \citep{breiman2001} and gradient-boosted trees \citep{chen2016xgboost} were fitted as separate binary classifiers for each threshold. Random forests used 200 trees and a minimum leaf size of 40 respondents. Gradient-boosted trees were implemented using XGBoost with a learning rate of 0.1 and row and column subsampling rates of 0.8. Tree depth (1--3) and the number of trees (25--300) were selected using three-fold cross-validated log-loss within the sampled respondents.

As an additional comparator, we implemented multilevel regression and poststratification (MRP) using the raw attributes. A Bayesian multilevel logistic regression was fitted separately for each threshold, with varying intercepts for age group, sex, education, household type, marital status, province, and the six pairwise interactions among the four subgroup-defining attributes. Income and health attributes were included as fixed effects. Half-normal priors with a scale of 0.5 were placed on the standard deviations of the varying intercepts. Posterior inference used four chains, each with 250 draws following 250 tuning iterations.

For direct estimation, subgroup severity distributions and prevalence were calculated directly from the observed PHQ-9 scores of sampled respondents within each subgroup. For subgroups without sampled respondents, we used the empirical distribution of the full survey sample.

\subsubsection{Estimating subgroup prevalence and severity}

The fitted model was applied to every individual in the population frame. Averaging the calibrated exceedance probabilities within demographic subgroup $g$ yields
\begin{equation}
\hat\pi_g(\tau)
=
\frac1{N_g}
\sum_{i\in g}
\hat f_\tau(\phi_i).
\label{eq:saprev}
\end{equation}

The band probabilities of each subgroup were obtained by differencing as in Eq.~\eqref{eq:bands}, with $\pi(c_0)=1$ and $\pi(c_5)=0$. Under the proportional-odds model the exceedance probabilities are ordered by construction, $\hat\pi_g(5)\ge\hat\pi_g(10)\ge\hat\pi_g(15)\ge\hat\pi_g(20)$, so the band probabilities are non-negative and sum to one. For learners fitted separately for each threshold, the four subgroup-level values were clipped to $[0,1]$ and sorted in decreasing order before differencing (monotone rearrangement \citep{chernozhukov2010}); this step leaves the proportional-odds estimates unchanged.

\subsection{Evaluation measures}
\label{sec:eval}
Let $\pi_g$ be the true prevalence of subgroup $g$ at the clinical threshold ($Y\ge10$) and $\hat\pi_g$ its estimate, and let $p_g$ and $\hat p_g$ be the corresponding five-band distributions. For a single survey draw we computed two quantities over the set $\mathcal{G}$ of the 73 evaluated subgroups, with all subgroups weighted equally, so that small subgroups count as much as large ones. The prevalence error is the mean absolute error in percentage points,
\begin{equation}
\mathrm{MAE}=\frac{100}{|\mathcal{G}|}\sum_{g\in\mathcal{G}}\big|\hat\pi_g-\pi_g\big| .
\label{eq:mae}
\end{equation}
The distributional error is the total variation distance between the estimated and true band distributions, averaged over subgroups,
\begin{equation}
\mathrm{TVD}=\frac{1}{|\mathcal{G}|}\sum_{g\in\mathcal{G}}
   \tfrac12\sum_{k=1}^{5}\big|\hat p_{gk}-p_{gk}\big| ,\label{eq:tvd}
\end{equation}
which lies in $[0,1]$ and does not account for the ordering of the severity bands. Each measure was computed for every draw and then averaged over the 200 draws.

\bibliographystyle{unsrtnat}
\bibliography{references}

\clearpage
\singlespacing
\setlength{\parskip}{0.35em}
\setcounter{secnumdepth}{2}
\setcounter{section}{0}
\setcounter{table}{0}
\setcounter{figure}{0}
\setcounter{equation}{0}
\renewcommand{\thesection}{\Alph{section}}
\renewcommand{\thesubsection}{\thesection.\arabic{subsection}}
\renewcommand{\thetable}{S\arabic{table}}
\renewcommand{\thefigure}{S\arabic{figure}}
\renewcommand{\theequation}{S\arabic{equation}}
\renewcommand{\theHtable}{S\arabic{table}}
\renewcommand{\theHfigure}{S\arabic{figure}}
\renewcommand{\theHequation}{S\arabic{equation}}

\begin{center}
{\Large\bfseries Supplementary Information}\\[0.5em]
\end{center}
\vspace{1em}

\section{Raw LLM Responses}
\label{sec:supp-raw}
Table~\ref{tab:raw} reports the level of depressive symptoms implied by the raw LLM responses, computed over the whole frame with no survey and no calibration, and the correlation between the raw and observed values over the 73 subgroups. Despite large errors in level, the rank correlation for subgroup mean PHQ-9 scores was $\rho=0.93$--$0.94$; for example, Llama-3.1-8B overestimated the reference prevalence by a factor of $13.4$ but retained a rank correlation of $0.87$ for subgroup prevalence.

\begin{table}[htbp]
\centering\small
\caption{\textbf{Level and subgroup ordering implied by raw LLM responses.} Mean PHQ-9 total and prevalence ($\pi(10)$, \%) over the frame, where the total is the sum of the nine expected item responses and the prevalence is the share of frame members whose total was 10 or higher, and Pearson $r$ and Spearman $\rho$ between raw and observed subgroup values over the 73 subgroups. Demographic and health attributes.}
\label{tab:raw}
\begin{tabular}{lcccccc}
\toprule
& \multicolumn{2}{c}{Level} & \multicolumn{2}{c}{Mean PHQ-9 total} & \multicolumn{2}{c}{Prevalence $\pi(10)$} \\
\cmidrule(lr){2-3}\cmidrule(lr){4-5}\cmidrule(lr){6-7}
Model & Mean total & $\pi(10)$ (\%) & $r$ & $\rho$ & $r$ & $\rho$ \\
\midrule
Llama-3.1-8B & $11.4$ & $63.6$ & $0.91$ & $0.93$ & $0.83$ & $0.87$ \\
Qwen2.5-7B & $3.1$ & $1.7$ & $0.91$ & $0.94$ & $0.83$ & $0.86$ \\
Mistral-7B & $4.9$ & $15.6$ & $0.93$ & $0.94$ & $0.91$ & $0.92$ \\
\midrule
Observed & $2.57$ & $4.76$ & -- & -- & -- & -- \\
\bottomrule
\end{tabular}
\end{table}

\section{Robustness of the Main Comparison}
\label{sec:supp-num}
Table~\ref{tab:npj-main} gives the errors at $n=200$ under simple random sampling and under stratified sampling, which ensured at least one respondent per subgroup, with the survey-to-survey variability of the error. Direct estimation had larger errors under stratified sampling (TVD, 0.299 versus 0.208) because each subgroup was then estimated from its own few respondents rather than from the distribution of the whole survey sample.

\begin{table}[htbp]\centering\small
\caption{\textbf{Error of each estimator at $n=200$ by sampling design.} Mean $\pm$ standard deviation over 200 survey samples, demographic and health attributes.}
\label{tab:npj-main}
\setlength{\tabcolsep}{4pt}
\begin{tabular}{llcc}
\toprule
Learner & Input & TVD & MAE \\
\midrule
\multicolumn{4}{l}{\textbf{a}\enspace Simple random sampling} \\
\midrule
Direct & -- & 0.208\,{\scriptsize$\pm$0.021} & 7.44\,{\scriptsize$\pm$1.30} \\
\addlinespace
Logistic regression & raw attributes $x$ & 0.073\,{\scriptsize$\pm$0.016} & 2.69\,{\scriptsize$\pm$0.84} \\
 & $\phi$, Llama-3.1-8B & 0.049\,{\scriptsize$\pm$0.010} & 1.95\,{\scriptsize$\pm$0.79} \\
 & $\phi$, Qwen2.5-7B & 0.050\,{\scriptsize$\pm$0.011} & 1.99\,{\scriptsize$\pm$0.70} \\
 & $\phi$, Mistral-7B & 0.049\,{\scriptsize$\pm$0.010} & 1.98\,{\scriptsize$\pm$0.77} \\
\addlinespace
Random forest & raw attributes $x$ & 0.065\,{\scriptsize$\pm$0.009} & 2.49\,{\scriptsize$\pm$0.52} \\
 & $\phi$, Llama-3.1-8B & 0.050\,{\scriptsize$\pm$0.010} & 1.87\,{\scriptsize$\pm$0.75} \\
 & $\phi$, Qwen2.5-7B & 0.049\,{\scriptsize$\pm$0.011} & 1.99\,{\scriptsize$\pm$0.69} \\
 & $\phi$, Mistral-7B & 0.051\,{\scriptsize$\pm$0.011} & 2.03\,{\scriptsize$\pm$0.69} \\
\addlinespace
Gradient-boosted trees & raw attributes $x$ & 0.063\,{\scriptsize$\pm$0.012} & 2.48\,{\scriptsize$\pm$0.80} \\
 & $\phi$, Llama-3.1-8B & 0.051\,{\scriptsize$\pm$0.010} & 2.02\,{\scriptsize$\pm$0.83} \\
 & $\phi$, Qwen2.5-7B & 0.052\,{\scriptsize$\pm$0.011} & 2.15\,{\scriptsize$\pm$0.74} \\
 & $\phi$, Mistral-7B & 0.052\,{\scriptsize$\pm$0.011} & 2.05\,{\scriptsize$\pm$0.74} \\
\midrule
\multicolumn{4}{l}{\textbf{b}\enspace Stratified sampling} \\
\midrule
Direct & -- & 0.299\,{\scriptsize$\pm$0.022} & 9.88\,{\scriptsize$\pm$1.77} \\
\addlinespace
Logistic regression & raw attributes $x$ & 0.067\,{\scriptsize$\pm$0.013} & 2.39\,{\scriptsize$\pm$0.62} \\
 & $\phi$, Llama-3.1-8B & 0.047\,{\scriptsize$\pm$0.011} & 1.82\,{\scriptsize$\pm$0.71} \\
 & $\phi$, Qwen2.5-7B & 0.047\,{\scriptsize$\pm$0.010} & 1.89\,{\scriptsize$\pm$0.66} \\
 & $\phi$, Mistral-7B & 0.047\,{\scriptsize$\pm$0.010} & 1.82\,{\scriptsize$\pm$0.70} \\
\addlinespace
Random forest & raw attributes $x$ & 0.061\,{\scriptsize$\pm$0.008} & 2.34\,{\scriptsize$\pm$0.52} \\
 & $\phi$, Llama-3.1-8B & 0.047\,{\scriptsize$\pm$0.010} & 1.76\,{\scriptsize$\pm$0.71} \\
 & $\phi$, Qwen2.5-7B & 0.046\,{\scriptsize$\pm$0.010} & 1.90\,{\scriptsize$\pm$0.66} \\
 & $\phi$, Mistral-7B & 0.049\,{\scriptsize$\pm$0.010} & 1.89\,{\scriptsize$\pm$0.65} \\
\addlinespace
Gradient-boosted trees & raw attributes $x$ & 0.061\,{\scriptsize$\pm$0.011} & 2.34\,{\scriptsize$\pm$0.74} \\
 & $\phi$, Llama-3.1-8B & 0.049\,{\scriptsize$\pm$0.010} & 1.87\,{\scriptsize$\pm$0.77} \\
 & $\phi$, Qwen2.5-7B & 0.049\,{\scriptsize$\pm$0.010} & 1.98\,{\scriptsize$\pm$0.62} \\
 & $\phi$, Mistral-7B & 0.049\,{\scriptsize$\pm$0.010} & 1.91\,{\scriptsize$\pm$0.68} \\
\bottomrule
\end{tabular}
\end{table}

Table~\ref{tab:npj-paired} compares the LLM-derived predictors with the raw attributes survey by survey. Because both are evaluated on the same 200 draws, the difference in error can be computed for each survey sample, for $n=200$ and 400. The mean difference averages this difference over the 200 draws, after averaging the three LLMs within each draw, and is given with its 95\% Monte Carlo interval. The share of surveys is the percentage of draws in which the LLM-derived predictors had the smaller error, computed for each LLM and reported as the mean over the three LLMs with their minimum and maximum in parentheses.

\begin{table}[htbp]\centering\scriptsize
\caption{\textbf{Paired difference in error between the LLM-derived predictors and the raw attributes.} Error with the LLM-derived predictors minus error on the raw attributes, same learner and same survey draw; negative favors the LLM-derived predictors.}
\label{tab:npj-paired}
\begin{tabular}{llcllll}
\toprule
 & & & \multicolumn{2}{c}{Prevalence error (pp)} & \multicolumn{2}{c}{Severity TVD} \\
\cmidrule(lr){4-5}\cmidrule(lr){6-7}
Regime & Learner & $n$ & Mean difference & \% surveys & Mean difference & \% surveys \\
\midrule
Demographic + health & Logistic regression & 200 & $-$0.72 [$-$0.82, $-$0.62] & 88 (86--90) & $-$0.024 [$-$0.026, $-$0.022] & 97 (96--98) \\
 &  & 400 & $-$0.52 [$-$0.58, $-$0.46] & 90 (88--91) & $-$0.017 [$-$0.018, $-$0.016] & 95 (94--96) \\
 & Random forest & 200 & $-$0.53 [$-$0.57, $-$0.48] & 96 (96--96) & $-$0.015 [$-$0.016, $-$0.015] & 100 (99--100) \\
 &  & 400 & $-$0.36 [$-$0.39, $-$0.34] & 95 (92--96) & $-$0.009 [$-$0.009, $-$0.008] & 98 (98--99) \\
 & Gradient-boosted trees & 200 & $-$0.40 [$-$0.49, $-$0.32] & 73 (66--77) & $-$0.012 [$-$0.013, $-$0.010] & 91 (90--94) \\
 &  & 400 & $-$0.33 [$-$0.38, $-$0.27] & 82 (74--89) & $-$0.008 [$-$0.009, $-$0.007] & 90 (81--94) \\
\midrule
Demographic only & Logistic regression & 200 & $-$0.50 [$-$0.58, $-$0.42] & 82 (76--86) & $-$0.015 [$-$0.017, $-$0.013] & 86 (84--88) \\
 &  & 400 & $-$0.32 [$-$0.37, $-$0.27] & 81 (67--89) & $-$0.009 [$-$0.011, $-$0.008] & 83 (77--88) \\
 & Random forest & 200 & $-$0.08 [$-$0.15, $-$0.00] & 65 (51--72) & $-$0.005 [$-$0.006, $-$0.004] & 73 (66--80) \\
 &  & 400 & $-$0.08 [$-$0.12, $-$0.03] & 60 (39--72) & $-$0.003 [$-$0.004, $-$0.002] & 66 (56--74) \\
 & Gradient-boosted trees & 200 & $-$0.11 [$-$0.21, $-$0.03] & 56 (44--62) & $-$0.004 [$-$0.006, $-$0.003] & 64 (57--69) \\
 &  & 400 & $-$0.08 [$-$0.14, $-$0.01] & 53 (34--68) & $-$0.004 [$-$0.005, $-$0.003] & 67 (55--78) \\
\bottomrule
\end{tabular}
\end{table}

Table~\ref{tab:size-cell30} repeats main-text Table~\ref{tab:size} over the 88 subgroups with at least 30 frame members instead of the 73 with at least 100. The errors of the model-based estimators were larger, but the comparisons between estimators and inputs were the same.

\begin{table}[htbp]\centering\small
\caption{\textbf{Error of subgroup estimates when subgroups with at least 30 frame members were evaluated.} As main-text Table~\ref{tab:size}, but evaluated over the 88 subgroups with at least 30 frame members (99.8\% of the frame). Results are averaged over 200 survey samples under simple random sampling.}
\label{tab:size-cell30}
\setlength{\tabcolsep}{5pt}
\begin{tabular}{rcccccccc}
\toprule
 & & & \multicolumn{2}{c}{Logistic regression} & \multicolumn{2}{c}{Random forest} & \multicolumn{2}{c}{Gradient-boosted trees} \\
\cmidrule(lr){4-5}\cmidrule(lr){6-7}\cmidrule(lr){8-9}
$n$ & Direct & MRP ($x$) & $x$ & $\phi$ & $x$ & $\phi$ & $x$ & $\phi$ \\
\midrule
\multicolumn{9}{l}{\emph{Severity distribution error (TVD)}} \\
200 & 0.204 & 0.090 & 0.082 & 0.057 & 0.075 & 0.058 & 0.072 & 0.059 \\
400 & 0.210 & 0.075 & 0.066 & 0.049 & 0.060 & 0.050 & 0.060 & 0.052 \\
600 & 0.204 & 0.067 & 0.059 & 0.046 & 0.055 & 0.048 & 0.056 & 0.050 \\
800 & 0.200 & 0.062 & 0.054 & 0.045 & 0.051 & 0.046 & 0.053 & 0.049 \\
2{,}000 & 0.163 & 0.049 & 0.043 & 0.043 & 0.044 & 0.043 & 0.045 & 0.045 \\
\midrule
\multicolumn{9}{l}{\emph{Prevalence error, PHQ-9 $\geq 10$ (MAE, percentage points)}} \\
200 & 7.40 & 3.23 & 3.17 & 2.39 & 2.91 & 2.38 & 2.98 & 2.51 \\
400 & 7.72 & 2.75 & 2.55 & 2.00 & 2.34 & 1.99 & 2.42 & 2.05 \\
600 & 7.73 & 2.55 & 2.32 & 1.91 & 2.14 & 1.90 & 2.24 & 1.95 \\
800 & 7.75 & 2.44 & 2.15 & 1.84 & 1.96 & 1.81 & 2.08 & 1.86 \\
2{,}000 & 6.57 & 1.99 & 1.81 & 1.73 & 1.71 & 1.65 & 1.81 & 1.72 \\
\bottomrule
\end{tabular}
\end{table}

\section{Principal Components of the Raw Attributes}
\label{sec:supp-pca}
To examine the role of input dimensionality, we compared $\phi$ with the first nine principal components of $x$, computed from the standardized attributes of the population frame (Table~\ref{tab:pca9}). At $n=200$, reducing $x$ to nine principal components did not decrease the TVD for gradient-boosted trees (0.063 with $x$ and 0.068 with the principal components). TVD was lower with $\phi$ than with the nine principal components across all three models at sample sizes up to 800. At $n=2{,}000$, the differences between the two representations were no greater than 0.002. Matching the input dimensionality through principal component analysis therefore did not eliminate the differences in estimation accuracy observed at smaller sample sizes.

\begin{table}[htbp]\centering\small
\caption{\textbf{Raw attributes reduced to nine principal components.} TVD of the severity distribution for each learner fitted to the raw attributes $x$, to their first nine principal components.}
\label{tab:pca9}
\setlength{\tabcolsep}{3pt}
\begin{tabular}{r ccc ccc ccc}
\toprule
 & \multicolumn{3}{c}{Logistic regression} & \multicolumn{3}{c}{Random forest} & \multicolumn{3}{c}{Gradient-boosted trees} \\
\cmidrule(lr){2-4}\cmidrule(lr){5-7}\cmidrule(lr){8-10}
$n$ & $x$ & PCA-9 & $\phi$ & $x$ & PCA-9 & $\phi$ & $x$ & PCA-9 & $\phi$ \\
\midrule
200 & 0.073 & 0.064 & 0.049 & 0.065 & 0.064 & 0.050 & 0.063 & 0.068 & 0.052 \\
400 & 0.058 & 0.052 & 0.041 & 0.050 & 0.051 & 0.042 & 0.052 & 0.055 & 0.044 \\
600 & 0.051 & 0.048 & 0.039 & 0.045 & 0.046 & 0.040 & 0.047 & 0.049 & 0.042 \\
800 & 0.047 & 0.044 & 0.038 & 0.042 & 0.041 & 0.038 & 0.044 & 0.045 & 0.040 \\
2{,}000 & 0.037 & 0.037 & 0.035 & 0.035 & 0.035 & 0.035 & 0.037 & 0.037 & 0.036 \\
\bottomrule
\end{tabular}
\end{table}

\section{Frame Information}
\label{sec:supp-frame}

\subsection{Demographic attributes only}
\begin{figure}[htbp]\centering
\includegraphics[width=\textwidth]{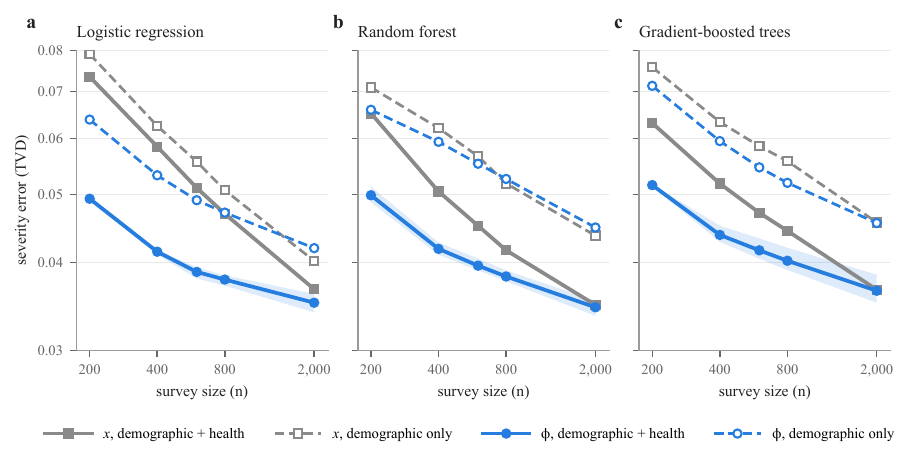}
\caption{\textbf{Survey-size comparison for all three learners.} Severity-distribution error (TVD) against survey size; solid, demographic and health attributes; dashed, demographic attributes only.}
\label{fig:supp-budget-all}
\end{figure}

Table~\ref{tab:supp-frame-llm} gives the errors of gradient-boosted trees for each LLM under the three levels of frame information. Supplementary Fig.~\ref{fig:supp-budget-all} compares the two levels for all three learners across survey sizes.

\begin{table}[htbp]\centering\small
\caption{\textbf{Error of gradient-boosted trees by survey size, frame information and LLM.} Raw attributes $x$ or the LLM-derived predictors $\phi$ of each LLM; with assigned health, only $\phi$ is shown; simple random sampling, mean over 200 survey samples. TVD, total variation distance of the severity distribution; MAE, mean absolute error of prevalence (PHQ-9 $\geq 10$, percentage points).}
\label{tab:supp-frame-llm}
\setlength{\tabcolsep}{4pt}
\begin{tabular}{r cccc cccc}
\toprule
 & \multicolumn{4}{c}{TVD} & \multicolumn{4}{c}{MAE} \\
\cmidrule(lr){2-5}\cmidrule(lr){6-9}
$n$ & $x$ & Llama & Qwen & Mistral & $x$ & Llama & Qwen & Mistral \\
\midrule
\multicolumn{9}{l}{\emph{Demographic attributes only}} \\
200 & 0.076 & 0.070 & 0.074 & 0.070 & 2.91 & 2.71 & 2.94 & 2.74 \\
400 & 0.063 & 0.060 & 0.062 & 0.057 & 2.32 & 2.21 & 2.42 & 2.12 \\
600 & 0.059 & 0.055 & 0.057 & 0.052 & 2.11 & 1.96 & 2.26 & 1.90 \\
800 & 0.056 & 0.052 & 0.055 & 0.049 & 2.06 & 1.84 & 2.15 & 1.77 \\
2{,}000 & 0.046 & 0.046 & 0.048 & 0.042 & 1.73 & 1.58 & 1.88 & 1.47 \\
\addlinespace
\multicolumn{9}{l}{\emph{Demographic attributes and health assigned from published statistics}} \\
200 & -- & 0.059 & 0.058 & 0.064 & -- & 2.33 & 2.23 & 2.40 \\
400 & -- & 0.052 & 0.051 & 0.057 & -- & 1.97 & 1.87 & 2.05 \\
600 & -- & 0.049 & 0.048 & 0.054 & -- & 1.88 & 1.76 & 1.96 \\
800 & -- & 0.048 & 0.047 & 0.052 & -- & 1.82 & 1.70 & 1.91 \\
2{,}000 & -- & 0.044 & 0.042 & 0.049 & -- & 1.69 & 1.58 & 1.81 \\
\addlinespace
\multicolumn{9}{l}{\emph{Demographic and observed health attributes}} \\
200 & 0.063 & 0.051 & 0.052 & 0.052 & 2.48 & 2.02 & 2.15 & 2.05 \\
400 & 0.052 & 0.043 & 0.043 & 0.045 & 1.95 & 1.54 & 1.71 & 1.64 \\
600 & 0.047 & 0.041 & 0.041 & 0.043 & 1.78 & 1.43 & 1.60 & 1.54 \\
800 & 0.044 & 0.040 & 0.039 & 0.042 & 1.62 & 1.34 & 1.52 & 1.45 \\
2{,}000 & 0.037 & 0.036 & 0.035 & 0.038 & 1.35 & 1.18 & 1.38 & 1.32 \\
\bottomrule
\end{tabular}
\end{table}

\subsection{Health information from published statistics}
\label{sec:supp-proxy}
The published tables are listed in Table~\ref{tab:proxy-src}. All come from the report of the 2023 National Survey of Older Koreans.

\begin{table}[htbp]\centering\small
\caption{\textbf{Published proportions to which the assigned health items were fitted.}}
\label{tab:proxy-src}
\begin{tabular}{lcccc}
\toprule
 & \multicolumn{2}{c}{Functional limitation} & Self-rated health & Drinking \\
\cmidrule(lr){2-3}
 & $F\ge1$ & $F\ge2$ & poor or very poor & past year \\
\midrule
Overall & 18.6 & 8.7 & 22.1 & 37.3 \\
\addlinespace
\multicolumn{5}{l}{\emph{Sex}} \\
\quad Men & 17.2 & 7.5 & 17.9 & 59.3 \\
\quad Women & 19.7 & 9.7 & 25.4 & 20.0 \\
\addlinespace
\multicolumn{5}{l}{\emph{Age (years)}} \\
\quad 65--69 & 7.5 & 2.4 & 10.8 & 51.1 \\
\quad 70--74 & 12.5 & 4.4 & 19.5 & 39.9 \\
\quad 75--79 & 18.4 & 8.4 & 24.7 & 30.0 \\
\quad 80--84 & 30.4 & 15.4 & 34.6 & 24.3 \\
\quad 85--89 & 46.7 & 26.3 & 43.9 & 17.4 \\
\quad 90 or older & 71.5 & 44.3 & 49.1 & 9.9 \\
\addlinespace
\multicolumn{5}{l}{\emph{Spouse}} \\
\quad With spouse & 14.7 & 6.2 & 17.1 & 43.8 \\
\quad Without spouse & 24.5 & 12.6 & 29.7 & 27.4 \\
\addlinespace
\multicolumn{5}{l}{\emph{Household type}} \\
\quad Living alone & 22.1 & 10.9 & 29.6 & 28.7 \\
\quad Older couple & 14.5 & 6.2 & 17.1 & 43.9 \\
\quad With children & 29.7 & 16.5 & 25.4 & 28.6 \\
\quad Other & 17.2 & 5.1 & 18.7 & 40.1 \\
\addlinespace
\multicolumn{5}{l}{\emph{Education}} \\
\quad No schooling & 41.4 & 22.1 & 48.0 & 17.9 \\
\quad Elementary & 22.5 & 11.5 & 29.1 & 25.5 \\
\quad Middle school & 14.5 & 6.2 & 20.0 & 39.8 \\
\quad High school & 10.7 & 4.0 & 10.7 & 50.6 \\
\quad College or higher & 10.4 & 3.2 & 8.1 & 51.5 \\
\addlinespace
\multicolumn{5}{l}{\emph{Functional limitation}} \\
\quad With limitation & -- & -- & 48.1 & 27.2 \\
\quad Without limitation & -- & -- & 16.5 & 39.5 \\
\bottomrule
\end{tabular}
\end{table}

Figure~\ref{fig:proxy}b in the main text shows gradient-boosted trees, averaged over the three LLMs; Table~\ref{tab:supp-frame-llm} gives each LLM across survey sizes, and Table~\ref{tab:supp-proxy-learners} gives all three learners at $n=200$.

\begin{table}[htbp]\centering\small
\caption{\textbf{Health assigned from published statistics, all three learners.} Demo.\ only, the LLM received the demographic attributes only. Demo.\,+\,assigned, the LLM also received functional limitation, self-rated health and drinking assigned to each frame member from published one-way tables (Table~\ref{tab:proxy-src}). Demo.\,+\,health, the LLM also received each frame member's own recorded health attributes, as in the demographic-and-health regime of the main text.}
\label{tab:supp-proxy-learners}
\setlength{\tabcolsep}{4pt}
\begin{tabular}{llcccccc}
\toprule
 & & \multicolumn{3}{c}{Severity TVD} & \multicolumn{3}{c}{Prevalence error (pp)} \\
\cmidrule(lr){3-5}\cmidrule(lr){6-8}
 & & Demo. & Demo.\,+ & Demo.\,+ & Demo. & Demo.\,+ & Demo.\,+ \\
Learner & LLM & only & assigned & health & only & assigned & health \\
\midrule
Logistic regression & Llama-3.1-8B & 0.065 & 0.062 & 0.049 & 2.38 & 2.29 & 1.95 \\
 & Qwen2.5-7B & 0.065 & 0.057 & 0.050 & 2.50 & 2.22 & 1.99 \\
 & Mistral-7B & 0.062 & 0.062 & 0.049 & 2.29 & 2.32 & 1.98 \\
\addlinespace
Random forest & Llama-3.1-8B & 0.065 & 0.058 & 0.050 & 2.53 & 2.30 & 1.87 \\
 & Qwen2.5-7B & 0.069 & 0.056 & 0.049 & 2.82 & 2.21 & 1.99 \\
 & Mistral-7B & 0.063 & 0.063 & 0.051 & 2.49 & 2.43 & 2.03 \\
\addlinespace
Gradient-boosted trees & Llama-3.1-8B & 0.070 & 0.059 & 0.051 & 2.71 & 2.33 & 2.02 \\
 & Qwen2.5-7B & 0.074 & 0.058 & 0.052 & 2.94 & 2.23 & 2.15 \\
 & Mistral-7B & 0.070 & 0.064 & 0.052 & 2.74 & 2.40 & 2.05 \\
\bottomrule
\end{tabular}
\end{table}

\section{Another Instrument and Another Country}
\label{sec:supp-transfer}

\subsection{National Survey of Older Koreans}
\label{sec:supp-sgds}
The analysis with another instrument used data from the 2023 National Survey of Older Koreans. This survey measures depression using the Korean version of the Short Geriatric Depression Scale (SGDS-K) rather than the PHQ-9. We retained the $9{,}951$ respondents with complete SGDS-K responses and grouped them according to the same four demographic attributes used in the main experiments, resulting in $91$ demographic subgroups, of which $48$ contain at least $30$ respondents.

\subsection{Demographic and Family Health Survey of Peru}
\label{sec:supp-peru}
The analysis in another country used the 2023 Demographic and Family Health Survey of Peru, conducted by the Instituto Nacional de Estad\'istica e Inform\'atica (INEI). We retained the $3{,}262$ respondents aged 65 years or older with all nine PHQ-9 items and grouped them into 12 subgroups.

\begin{table}[htbp]\centering\scriptsize
\caption{\textbf{SGDS-K: prevalence error by learner and input.} Prevalence MAE (percentage points) at three cut-points; $n=200$.}
\label{tab:supp-sgds}
\setlength{\tabcolsep}{3pt}
\begin{tabular}{llcccccc}
\toprule
& & \multicolumn{3}{c}{Demographic only} & \multicolumn{3}{c}{Demographic + health} \\
\cmidrule(lr){3-5}\cmidrule(lr){6-8}
Learner & Input & $\geq 5$ & $\geq 8$ & $\geq 11$ & $\geq 5$ & $\geq 8$ & $\geq 11$ \\
\midrule
Logistic regression & $x$ & 8.09 & 5.07 & 2.67 & 7.28 & 4.64 & 2.50 \\
 & $\phi$, Llama-3.1-8B & 6.28 & 4.04 & 2.43 & 4.81 & 3.36 & 2.16 \\
 & $\phi$, Qwen2.5-7B & 7.03 & 4.46 & 2.58 & 4.38 & 3.14 & 2.19 \\
 & $\phi$, Mistral-7B & 6.09 & 4.11 & 2.46 & 4.74 & 3.39 & 2.17 \\
\addlinespace
Random forest & $x$ & 7.83 & 5.18 & 2.91 & 7.77 & 5.13 & 2.89 \\
 & $\phi$, Llama-3.1-8B & 6.51 & 4.33 & 2.63 & 4.57 & 3.17 & 2.08 \\
 & $\phi$, Qwen2.5-7B & 5.84 & 3.95 & 2.48 & 4.53 & 3.10 & 2.06 \\
 & $\phi$, Mistral-7B & 6.26 & 4.28 & 2.59 & 4.67 & 3.19 & 2.07 \\
\addlinespace
Gradient-boosted trees & $x$ & 7.20 & 5.17 & 3.12 & 5.99 & 4.40 & 2.80 \\
 & $\phi$, Llama-3.1-8B & 6.36 & 4.41 & 2.78 & 4.65 & 3.43 & 2.33 \\
 & $\phi$, Qwen2.5-7B & 6.22 & 4.34 & 2.78 & 4.54 & 3.27 & 2.29 \\
 & $\phi$, Mistral-7B & 6.28 & 4.42 & 2.78 & 4.66 & 3.40 & 2.30 \\
\bottomrule
\end{tabular}
\end{table}

\begin{table}[htbp]\centering\small
\caption{\textbf{Peru: error by learner and input.} TVD of the severity distribution and prevalence MAE (PHQ-9 $\geq 10$, percentage points); demographic attributes only, $n=200$.}
\label{tab:supp-peru}
\begin{tabular}{llcc}
\toprule
Learner & Input & TVD & Prevalence MAE \\
\midrule
Logistic regression & $x$ & 0.070 & 3.31 \\
 & $\phi$, Llama-3.1-8B & 0.070 & 2.92 \\
 & $\phi$, Qwen2.5-7B & 0.074 & 3.43 \\
 & $\phi$, Mistral-7B & 0.069 & 2.91 \\
\addlinespace
Random forest & $x$ & 0.087 & 4.34 \\
 & $\phi$, Llama-3.1-8B & 0.074 & 2.90 \\
 & $\phi$, Qwen2.5-7B & 0.074 & 3.32 \\
 & $\phi$, Mistral-7B & 0.070 & 2.84 \\
\addlinespace
Gradient-boosted trees & $x$ & 0.082 & 3.69 \\
 & $\phi$, Llama-3.1-8B & 0.077 & 3.22 \\
 & $\phi$, Qwen2.5-7B & 0.077 & 3.45 \\
 & $\phi$, Mistral-7B & 0.073 & 3.16 \\
\bottomrule
\end{tabular}
\end{table}

\section{Data and Prompts}
\label{sec:supp-data}

\subsection{Korea Community Health Survey}
\label{sec:supp-chs}
This study used data from the 2025 Korea Community Health Survey (KCHS). The dataset is available from the Korea Disease Control and Prevention Agency (KDCA) through the official KCHS website upon application (\url{https://chs.kdca.go.kr}). In this survey, each respondent is represented by seven census-available demographic attributes together with physical health information. Table~\ref{tab:columns} lists the variables used in this study.

\begin{table}[htbp]
\centering\small
\caption{\textbf{Variables used from the KCHS extract.}}
\label{tab:columns}
\begin{tabular}{lll}
\toprule
Variable & Description & Role \\
\midrule
\texttt{c\_age} & Age band ($65$ to $74$, $75$ to $84$, $85+$) & defines a subgroup \\
\texttt{c\_sex} & Sex & defines a subgroup \\
\texttt{c\_edu} & Education ($4$ levels) & defines a subgroup \\
\texttt{c\_hh} & Household type ($4$ levels) & defines a subgroup \\
\texttt{age} & Age in years, $65+$ & conditioning \\
\texttt{region} & Province ($15$ levels) & conditioning \\
\texttt{c\_mar} & Marital status ($3$ levels) & conditioning \\
\texttt{income\_won} & Monthly household income, $10^4$ KRW & conditioning \\
\texttt{health\_ctx} & Chronic conditions, mobility, pain, & conditioning \\
 & \quad bed confinement, smoking, walking & \quad \\
\midrule
\texttt{Q4\_1} to \texttt{Q4\_9} & PHQ-9 items & outcome \\
\bottomrule
\end{tabular}
\end{table}

We treat the observed demographic profiles as a finite population and the PHQ-9 responses as reference outcomes. Estimation subgroups are defined by four of the seven attributes, namely age band, sex, education and household type, which gives $96$ combinations. We retain the $73$ with at least $100$ members, covering $98.7\%$ of the study population, and their sizes range from $107$ to $7{,}723$.

\subsection{Prompts}
\label{sec:supp-prompts}
All PHQ-9 analyses use English prompts. Each query consists of the system prompt below and a user prompt that pairs one person's profile with one PHQ-9 item; the nine items are asked in separate queries.

\subsubsection*{System prompt}
The system prompt defines the model's role, instructs it to respond consistently with the assigned persona and requires a single option number as output. It gives no instruction on how older adults should be portrayed.

\begin{quote}\small\ttfamily\raggedright
You are a Korean older adult responding to the Community Health Survey (KCHS).\\
Become the person described in the [Persona Profile] and answer the survey exactly as they would.\\[0.4em]
Rules:\\
- Answer consistently with the persona's real life (household, health, occupation, daily routine)\\
- "Don't know" is not allowed; infer from the persona's situation\\
- Output must be a single option number as an integer. No explanation, symbols, or quotes
\end{quote}

\subsubsection*{User prompt}
The user prompt gives the profile, then the two-week lead-in, one item and its response options. An example for one frame member in the demographic-and-health regime is shown below; in the demographic-only regime the [Health status] line is omitted.

\begin{quote}\small\ttfamily\raggedright
[Profile]\\
Residence: Seoul\\
Age: 78 years\\
Sex: female\\
Monthly household income: about 50 man-won (10k KRW) per month\\
Education: middle school graduate\\
Marital status: widowed\\
Household type: living alone\\
{[Health status]} Chronic conditions: hypertension, diabetes, osteoporosis, no mobility limitation, some pain, non-smoker, walks 3 day(s) per week\\[0.4em]
Over the last 2 weeks, how often have you been bothered by any of the following problems?\\
$\langle$item$\rangle$\\
$\langle$options$\rangle$\\
Answer with a single integer:
\end{quote}

The nine items are
\begin{enumerate}\small
\item Little interest or pleasure in doing things
\item Feeling down, depressed, or hopeless
\item Trouble falling or staying asleep, or sleeping too much
\item Feeling tired or having little energy
\item Poor appetite or overeating
\item Feeling bad about yourself --- or that you are a failure or have let yourself or your family down
\item Trouble concentrating on things, such as reading the newspaper or watching television
\item Moving or speaking so slowly that other people could have noticed? Or the opposite --- being so fidgety or restless that you have been moving around a lot more than usual
\item Thoughts that you would be better off dead or of hurting yourself in some way
\end{enumerate}
with the options

\begin{quote}\small\ttfamily\raggedright
(1=Not at all (0-1 days), 2=Several days (2-6 days), 3=More than half the days (7-13 days), 4=Nearly every day (14 days))
\end{quote}
for items 1--8. Item 9 carries the day anchors that the source questionnaire gives it: 1=Not at all (0 days), 2=Several days (1-6 days), with options 3 and 4 unchanged.

\end{document}